\documentclass[conference]{IEEEtran}
\usepackage{times}

\usepackage[numbers]{natbib}
\usepackage{multicol}
\usepackage[bookmarks=true]{hyperref}
\usepackage{amsmath}
\usepackage{amssymb}
\usepackage{graphicx}
\usepackage{siunitx}
\usepackage{booktabs}
\usepackage{stfloats}
\usepackage{adjustbox}
\begin{document}

\title{Fast Online Learning for Magnetic Control}


\author{Dominik Berger$^{*\dagger}$, Jasan Zughaibi$^{*\dagger}$, Lucky Mohutsiwa$^{\dagger}$, Denis von Arx$^{\dagger}$, Quentin Boehler$^{\ddagger}$,\\
Michael Muehlebach$^{\S}$, Bradley J. Nelson$^{\dagger}$, Hao Ma$^{\P}$\\
$^{*}$These authors contributed equally to this work\\
$^{\dagger}$Multi-Scale Robotics Lab, ETH Z\"urich, 8092 Z\"urich, Switzerland\\
$^{\ddagger}$Medical Robotics Lab, ETH Z\"urich, 8092 Z\"urich, Switzerland\\
$^{\S}$WU Vienna University of Economics and Business, 1020 Vienna, Austria\\
$^{\P}$Intelligent Control Systems Group, ETH Z\"urich, 8092 Z\"urich, Switzerland\\
Email: dberge@ethz.ch, zjasan@ethz.ch, lmohutsiwa@ethz.ch, dvarx@ethz.ch, qboehler@ethz.ch,\\
michael.muehlebach@wu.ac.at, bnelson@ethz.ch, haomah@ethz.ch
}

\maketitle

\begin{abstract}
Electromagnetic navigation systems provide the actuation bandwidth needed for fast motion, but effects that are difficult to model, such as the elastic coupling of a continuum robot or nonlinearities of the magnetic field, limit tracking accuracy. We learn a feedforward wrench that compensates for these effects from scratch on the real-world system within minutes. A network predicts the wrench from a window of the reference trajectory and augments a pre-designed feedback controller. After each iteration, a quasi-Newton update uses the measured tracking error and a linear model to estimate the gradient and curvature of the tracking loss. We either derive this model analytically or identify it in the frequency domain.

Compared with feedback control alone on unseen trajectories, the learned wrench enables simultaneous tip position and orientation tracking on a magnetic continuum robot and reduces the RMS tip position error from 4.5 to 1.2 mm at a peak tip speed of about 8 cm/s. On a magnetic levitator, it reduces RMS position error from 20.7 to 1.7 mm at peak speeds above 35 cm/s. With the approximate gradient, learning converges within 20 minutes on the continuum robot and 15 minutes on the levitator. Increasing the training speeds in stages allows the levitator to reach 50 cm/s, where feedback control alone fails. Combined with a higher-level controller, the learned wrench also enables the continuum robot to balance a ball on its tip.
\end{abstract}

\IEEEpeerreviewmaketitle

\section*{Supplementary Material}
A video of our work can be found at \url{https://youtu.be/iWSzhpx7Tc8}.

\section{Introduction}
\label{sec:introduction}
Magnetic fields exert forces and torques on magnetic objects without physical contact, allowing them to be controlled wirelessly.
Applications range from steering medical devices, including guidewires~\cite{dreyfus2024helical}, catheters~\cite{gervasoni2024navion}, and microrobots for targeted drug delivery~\cite{landers2025microrobots}, to magnetic levitation~\cite{hartmann2025endtoend, schweitzer2009magnetic, singh2026levitation}.
Electromagnetic navigation systems (eMNS) generate these fields with coil arrays. 
Varying the coil currents allows eMNS to change the field rapidly without mechanically repositioning a permanent magnet, providing high actuation bandwidth~\cite{zughaibi2025dynamic}.
Furthermore, real-time feedback enables workspaces up to an order of magnitude larger than those achievable with conventional open-loop field control~\cite{zughaibi2025workspace}. This allows micro-guidewires to be steered at clinical-scale distances~\cite{zughaibi2026guidewire} and rigid bodies to be levitated across large air gaps~\cite{singh2026levitation}.

\begin{figure}[t]
  \centering
  \begin{minipage}[b]{0.31\columnwidth}\centering
        \includegraphics[height=3.2cm]{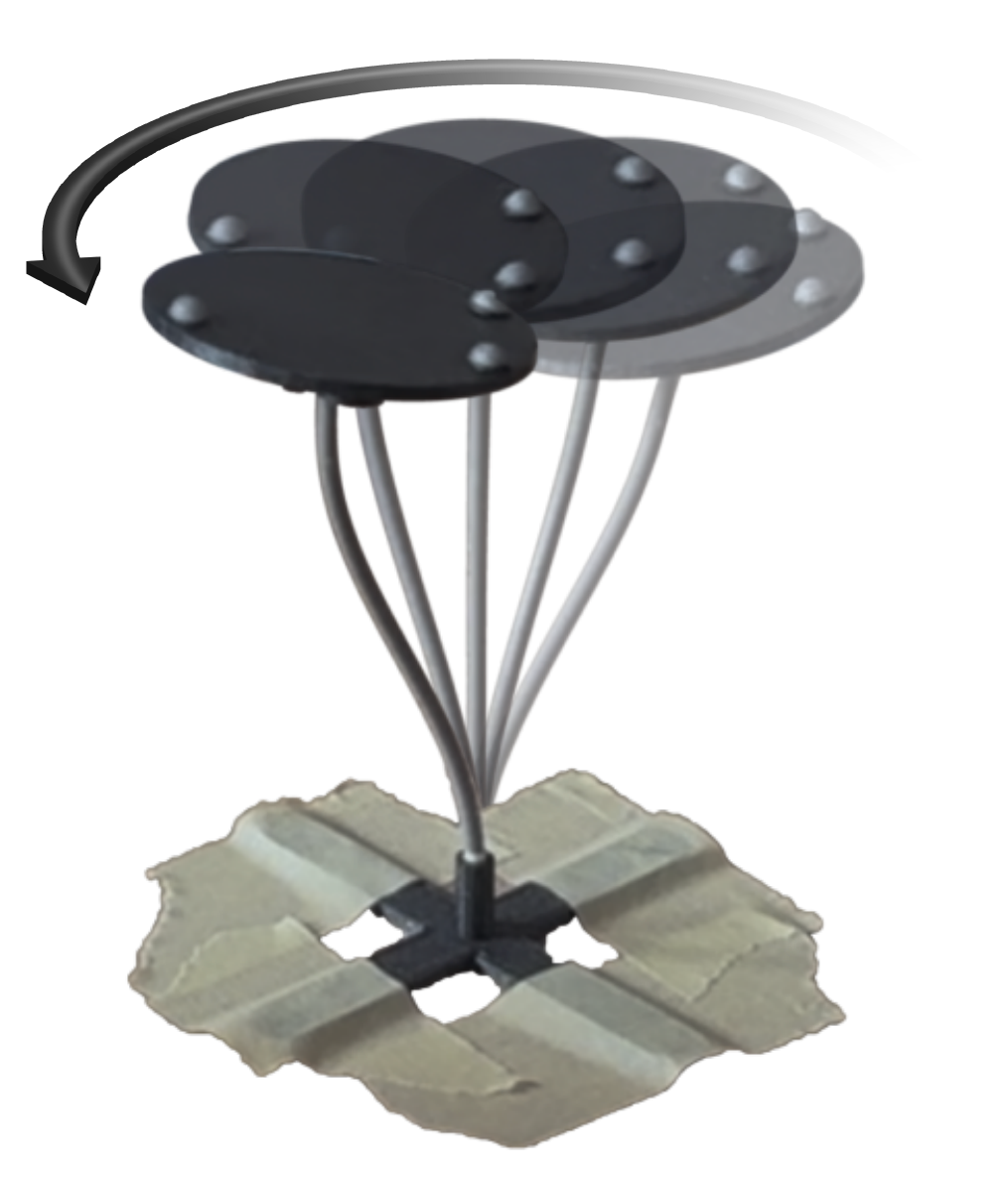}\\[1pt]
  \end{minipage}\hfill
  \begin{minipage}[b]{0.66\columnwidth}\centering
    \includegraphics[height=3.2cm]{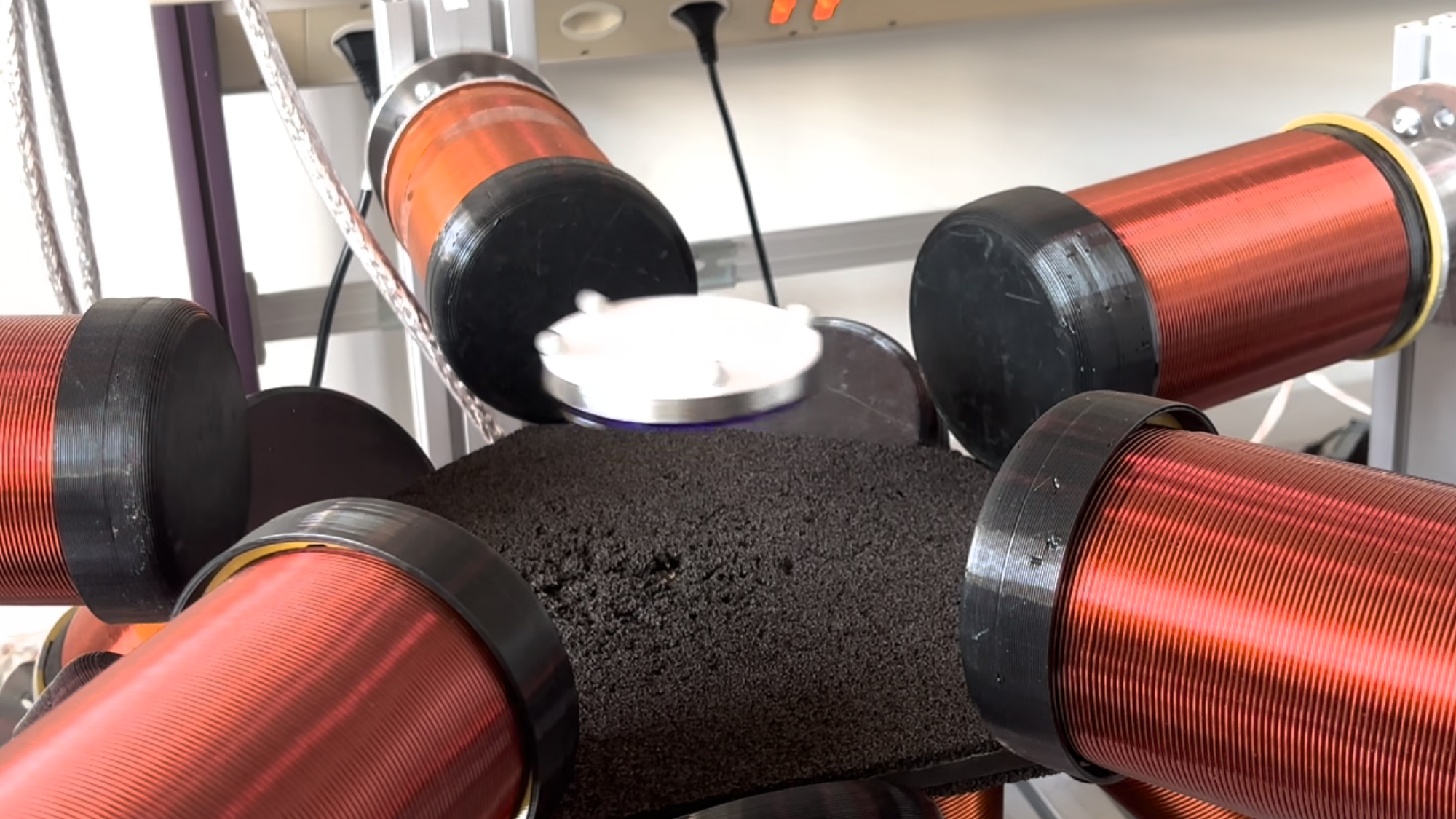}\\[1pt]
  \end{minipage}
  \vspace{-2mm}
  \caption{\textit{Left:}~Superimposed frames of the continuum robot after learning, moving its tip around a circle of \SI{2}{cm} radius while tilted \SI{10}{\degree} inwards, which feedback alone cannot achieve. \textit{Right:}~The electromagnetic navigation system with 13 coils, used in both settings, with the freely levitated object on its fastest evaluation trajectory, reaching \SI{50}{cm/s}.}
  \label{fig:seq}
  \vspace{-4mm}
\end{figure}

Operation in such large, remote workspaces brings new challenges for the accurate tracking of high-speed setpoint trajectories.
Magnetic fields vary nonlinearly in space, many magnetic systems, including levitated objects, are open-loop unstable~\cite{schweitzer2009magnetic}, and model errors and unmodeled disturbances act on the system.
With feedback alone, finite closed-loop bandwidth causes the system response to lag behind a rapidly varying reference.
If the reference trajectory is known in advance, a feedforward command can anticipate the required wrench, which keeps tracking errors small and avoids excessive feedback actions that could destabilize the system.
We study two settings in which these challenges arise, a magnetic continuum robot and a magnetic levitator (Fig.~\ref{fig:seq}). In both, the dominant effects are difficult to model, and parts of the model would need to be redesigned for each setup.

For the continuum robot, the elastic body couples translation and rotation and exhibits nonlinear mechanical behavior.
Consequently, feedback control tracks the tip position but fails to track its orientation when both are commanded simultaneously (Sec.~\ref{sec:results:robot}).
The robot's mechanical behavior also varies over time.

For the levitator, the so-called negative magnetic stiffness along at least one axis causes the magnetic force to reinforce small displacements from equilibrium, leading to open-loop instability~\cite{schweitzer2009magnetic}.
Additionally, field models commonly represent each magnet as a point dipole at a single location~\cite{singh2026levitation}.
The levitator's magnets, however, are large, and the field varies significantly across their volume~\cite{zughaibi2025workspace}, so this approximation loses accuracy.
Close to the coils, the magnets also magnetize the coil cores, which creates a significant disturbance force.

In this work, we use learning-based control to compensate for these effects and improve high-speed trajectory tracking during remote magnetic manipulation.
Recent studies applied iterative learning control to magnetic systems, but each learned feedforward correction was specific to a single periodic trajectory~\cite{sydora2026swingup, zughaibi2025dynamic}.
More general learning approaches often rely on simulation or pre-training before deployment and are sensitive to discrepancies between simulation and hardware~\cite{ma2026stochastic, nan2025efficient}. Here, an accurate simulator would require nonlinear models tailored to each setup.
We therefore apply the stochastic online optimization method of~\cite{ma2026stochastic} to learn a feedforward wrench from scratch, online on the real-world system within minutes.
A neural network maps a window of the setpoint trajectory to this wrench, which is added to the output of a lower-level stabilizing feedback controller.
To guide our updates, a simple linear model of the closed-loop dynamics provides an approximate gradient and curvature for a quasi-Newton step.
Although the model omits the effects causing tracking errors, it need only be sufficiently descriptive of the system dynamics for the approximate gradient to yield a descent direction~\cite{ma2026stochastic}.

To assess the generality of our approach, we consider two settings with different challenges: tip pose tracking on a magnetic continuum robot and high-speed trajectory tracking on a magnetic levitator.
Under these conditions, we aim to verify the following hypotheses:
\begin{itemize}
    \item[H1:] Even an approximate gradient provided by a linear model can speed up and stabilize the learning procedure compared to model-free algorithms.
    \item[H2:] A feedforward wrench learned online from setpoint trajectories sampled within the workspace generalizes to unseen trajectories drawn from the same distribution and achieves a lower expected tracking loss than the baselines.
    \item[H3:] A controller trained for tip pose tracking can be cascaded with a higher-level feedback controller to complete more complex tasks like ball balancing on the tip of the continuum robot without task-specific retraining.
\end{itemize}
We test H2 against feedback control alone in both settings and H3 on the continuum robot. Testing H1 is left for future work (Sec.~\ref{sec:discussion}).
On unseen trajectories, the learned wrench corrects the tip orientation of the continuum robot after about \SI{20}{\minute} of learning and reduces the root-mean-square (RMS) position error of the levitator by more than an order of magnitude after about \SI{15}{\minute}.
With staged speed increases, the levitator reaches \SI{50}{cm/s}, where feedback control alone fails.

\section{Related Work}
\label{sec:related}

\subsection{Learning-based Magnetic Control}

Model-based dynamic feedback control has enabled magnetic levitation over large ranges of motion~\cite{berkelman2013levitation}, the stabilization of inverted pendulums~\cite{zughaibi2025dynamic, zughaibi2025workspace}, and trajectory tracking of levitated bodies~\cite{singh2026levitation}. When a reference trajectory is executed repeatedly, iterative learning control augments feedback with a feedforward command refined using tracking errors from previous executions. In electromagnetic navigation, ILC has enabled tracking away from equilibrium, pendulum swing-up, and compensation for repeatable tracking errors in micro-guidewires~\cite{zughaibi2025dynamic, sydora2026swingup, zughaibi2026guidewire}. In these applications, however, each learned correction is specific to a single periodic trajectory.

Other learning-based approaches learn the magnetic control policy itself. A reinforcement learning policy for three-dimensional microrobot positioning was trained first in simulation and then on the physical system~\cite{abbasi2024autonomous}, and a microrobot swimming policy was learned directly on hardware~\cite{behrens2022smart}. For an industrial six-degree-of-freedom levitator, data recorded with an existing controller were used to train a neural network that replaces it~\cite{hartmann2025endtoend}. In contrast, our stabilizing feedback controller remains unchanged, and the algorithm learns an additive feedforward correction.

\subsection{Learning-based Trajectory Tracking}

Several approaches learn feedforward corrections for general reference trajectories using data or models obtained before deployment. For a soft robotic arm, ILC produced a feedforward correction for each training trajectory. A neural network used these corrections as training targets and learned to predict feedforward commands for new reference trajectories~\cite{ma2022learning}. Other approaches use recorded quadrotor flight data~\cite{li2017deep}, measurements from a precision linear motor~\cite{bolderman2024physics}, or a representation learned from earlier flights and adapted online to changing wind~\cite{oconnell2022neuralfly}. Model-based learning offers a way to learn online from limited data instead. PILCO evaluates candidate policies entirely on a learned probabilistic dynamics model~\cite{deisenroth2011pilco}. Stochastic online optimization, in contrast, uses an approximate model only to estimate the update direction, while the measured errors of the running system determine the correction~\cite{ma2026stochastic}. It has been extended to learn a dynamics model and a control policy online~\cite{nan2025efficient}. We build on this framework and apply its quasi-Newton update in feedforward form, with a fixed linear model of the closed loop providing the gradient and curvature, so that our network can start from scratch and learn online from the tracking error measured in each iteration.

\section{Experimental Platform}
\label{sec:platform}

\subsection{Electromagnetic Navigation System}
\begin{figure}[t]
  \centering
  \includegraphics[width=0.97\columnwidth]{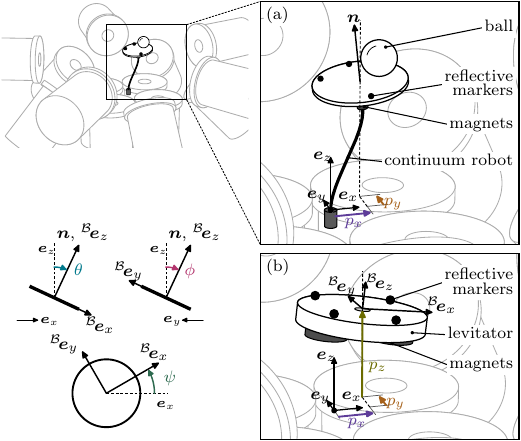}
  \vspace{-2mm}
   \caption{Electromagnetic navigation system (top left) with close-ups of both settings. (a)~Continuum robot, clamped at its base, with magnets and a marker plate at its tip, carrying the ball for balancing. (b)~Levitator with magnets and markers. Positions are given in the base frame $(\mathbf{e}_x, \mathbf{e}_y, \mathbf{e}_z)$. Pitch $\theta$, roll $\phi$ and yaw $\psi$ (bottom left) describe the orientation of the tip axis $\mathbf{n}$ and of the levitator's body frame $({}^{\mathcal{B}}\mathbf{e}_x, {}^{\mathcal{B}}\mathbf{e}_y, {}^{\mathcal{B}}\mathbf{e}_z)$.}
  \label{fig:platform}
  \vspace{-3mm}
\end{figure}

Both settings use the same eMNS with 13 electromagnets (Fig.~\ref{fig:platform}).
Electrical drivers set the coil currents, and a Vicon motion capture system measures the pose of the actuated object at \SI{1}{kHz}.
In both settings, the controlled pose components are collected in $\mathbf{y}$ and the corresponding torque and force components in the wrench $\mathbf{w}$.
A feedback controller computes a wrench $\mathbf{w}_{\mathrm{fb}}$ from the setpoint $\mathbf{y}^{\mathrm{SP}}$ and the pose estimate $\hat{\mathbf{y}}$ (Secs.~\ref{sec:platform:robot} and~\ref{sec:platform:levitator}) at \SI{1}{kHz}, and the wrench is mapped to coil currents following~\cite{zughaibi2025workspace} (Fig.~\ref{fig:architecture}).

\subsection{Magnetic Continuum Robot}
\label{sec:platform:robot}
The continuum robot is a torque coil of two layers of drawn stainless steel 316 wire with a Pebax 35D coating, clamped at its base near the center of the workspace.
For ball balancing (Sec.~\ref{sec:method:ball}), the tip carries a plate with motion-capture markers.
To generate the torque required to actuate the plate, we mount twelve cylindrical N52 magnets beneath it in four stacks of three. Each magnet is \SI{5}{mm} in diameter and \SI{2}{mm} in height.
Because the plate is substantially heavier than the robot body, stabilizing feedback is required to keep the robot upright. 
For the continuum robot, $\mathbf{y} = (\phi, \theta, p_x, p_y)^\top$ contains roll, pitch and horizontal position of the tip, and $\mathbf{w} = (\tau_x, \tau_y, f_x, f_y)^\top$ the corresponding torques and forces.
The feedback wrench $\mathbf{w}_{\mathrm{fb}}$ is computed by a manually tuned proportional-derivative controller.
The controller must compensate for the measurement delay of approximately \SI{3}{ms} to prevent limit-cycle oscillations about a fixed reference pose. A Kalman filter based on a linear model predicts the current pose $\hat{\mathbf{y}}$ from the delayed measurement and the wrenches applied during the delay. The learner uses the same linear model of the robot. Since the robot cannot be operated without feedback, this model is identified in closed-loop. 
As in~\cite{ma2022learning, zughaibi2025dynamic}, a random-phase multisine excitation~\cite{pintelon2012system} is added to the wrench, and the robot's frequency response is estimated from the cross-spectra with the excitation~\cite{pintelon2013closedloop}.
Assuming the dynamics decouple into two blocks, $(\theta, p_x)^\top = \mathbf{G}(s)\,(\tau_y, f_x)^\top$ and $(\phi, p_y)^\top = \mathbf{G}'(s)\,(\tau_x, f_y)^\top$, a $2 \times 2$ transfer function $\mathbf{G}(s)$ with second-order entries. $\mathbf{G}'(s)$ equals $\mathbf{G}(s)$ with the signs of the off-diagonal entries flipped.

\subsection{Magnetic Levitator}
\label{sec:platform:levitator}
The levitator is a ring with permanent magnets on two opposite sides and has a total mass of \SI{267}{g}.
Each side carries one N45 disc magnet of \SI{30}{mm} diameter and \SI{10}{mm} height and three discs of \SI{15}{mm} diameter and \SI{3}{mm} height.
It is levitated in air and controlled in six degrees of freedom.
For the levitator, $\mathbf{y} = (\phi, \theta, \psi, p_x, p_y, p_z)^\top$ contains its full orientation and position, and $\mathbf{w}$ the full torque and force.
The yaw angle $\psi$ receives a weight close to zero in the loss~\eqref{eq:loss}, since its errors are small.
The controller of~\cite{singh2026levitation} stabilizes the levitator without a Kalman filter, so $\hat{\mathbf{y}}$ is the measured pose.
The linear model has double-integrator dynamics with the mass and inertia of the levitator.

\section{Methodology}
\label{sec:method}

\begin{figure}[t]
  \centering
  \includegraphics[width=\columnwidth]{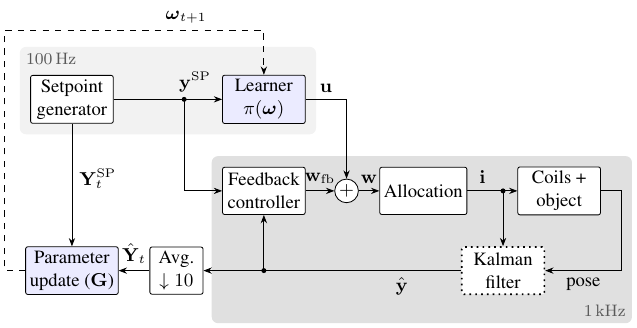}
  \vspace{-6mm}
  \caption{Control architecture, with the same structure in both settings. The Kalman filter (dotted outline) is used on the continuum robot only and predicts the current pose from the delayed measurement and the wrench realized by the coil currents. The dark region runs at \SI{1}{kHz} and the light region at \SI{100}{Hz}. Measurements are averaged to \SI{100}{Hz} for the learner. After each trajectory, the parameters are updated once (dashed arrow).}
  \label{fig:architecture}
  \vspace{-3mm}
\end{figure}

An online learner adds a feedforward wrench $\mathbf{u}$ to the output of the feedback controller, so that $\mathbf{w} = \mathbf{w}_{\mathrm{fb}} + \mathbf{u}$ (Fig.~\ref{fig:architecture}).
Since $\mathbf{u}$ enters the closed loop as an external input, it changes neither the closed-loop dynamics nor their stability in the sense of Lyapunov.
Large feedforward wrenches, or large tracking errors through the feedback wrench, can still drive the coil currents to their limits, which can destabilize the levitator.
The parameters are updated online using the gradient estimated with the linear model of each setting (Sec.~\ref{sec:platform}), and the convergence in the presence of modeling errors has been characterized in~\cite{ma2026stochastic}.

\subsection{Online Learning of a Feedforward Wrench}
\label{sec:method:learning}

We apply the online quasi-Newton method of~\cite{ma2026stochastic} in its feedforward form.
Training setpoint trajectories $\mathbf{Y}^{\mathrm{SP}}$ are drawn from a distribution $\mathcal{D}$, which covers the whole workspace, and the parameters $\boldsymbol{\omega}$ of the feedforward policy are chosen to minimize the expected tracking loss $\mathbb{E}_{\mathbf{Y}^{\mathrm{SP}} \sim \mathcal{D}}[l(\boldsymbol{\omega}; \mathbf{Y}^{\mathrm{SP}})]$.
In iteration $t$, the system tracks a sampled setpoint trajectory $\mathbf{Y}^{\mathrm{SP}}_t = (\mathbf{y}^{\mathrm{SP}\top}_{t,1}, \dots, \mathbf{y}^{\mathrm{SP}\top}_{t,N})^\top$ of $N$ samples while the parameters $\boldsymbol{\omega}_t$ are kept fixed.

\subsubsection{Policy}
At each sample $k$, the network $\pi$ maps a window of the setpoint trajectory to a wrench,
\begin{equation}
    \mathbf{u}_{t,k} = \pi\!\left(\boldsymbol{\omega}_t;\, \mathbf{y}^{\mathrm{SP}}_{t,k-h_l}, \dots, \mathbf{y}^{\mathrm{SP}}_{t,k+h_r}\right),
    \label{eq:policy}
\end{equation}
with $h_l = 40$ past and $h_r = 40$ future samples, covering \SI{0.4}{s} in each direction.
The network takes no measurements as input and therefore acts purely as feedforward.
The normalized input window is split into an orientation and a position group, which differ in units and dynamics, and each group is processed by its own temporal convolution.
A second convolutional layer and fully connected layers with leaky ReLU activations follow and process both groups jointly, so the coupling between orientation and position can still be learned.
The output is scaled to the expected wrench range.

\subsubsection{Loss and gradient}
The loss of iteration $t$ is
\begin{equation}
    l_t = \tfrac{1}{2}\, \mathbf{e}_t^\top \mathbf{Q}\, \mathbf{e}_t, \qquad \mathbf{e}_t = \hat{\mathbf{Y}}_t - \mathbf{Y}^{\mathrm{SP}}_t,
    \label{eq:loss}
\end{equation}
where $\hat{\mathbf{Y}}_t$ stacks the estimates, averaged to the sampling time of the learner.
The diagonal weight $\mathbf{Q}$ normalizes each component by its range and allows them to be weighted separately.
With $\mathbf{U}_t = (\mathbf{u}^\top_{t,1}, \dots, \mathbf{u}^\top_{t,N})^\top$, its gradient is
\begin{equation}
    \nabla_{\boldsymbol{\omega}} l_t = \mathbf{J}_t^\top \left(\frac{\partial \hat{\mathbf{Y}}_t}{\partial \mathbf{U}_t}\right)^{\!\top} \mathbf{Q}\, \mathbf{e}_t, \qquad \mathbf{J}_t = \frac{\partial \mathbf{U}_t}{\partial \boldsymbol{\omega}},
    \label{eq:gradient}
\end{equation}
where $\mathbf{J}_t$ is obtained by backpropagation.
As in~\cite{ma2026stochastic}, the sensitivity $\partial \hat{\mathbf{Y}}_t / \partial \mathbf{U}_t$ is approximated by a model-based matrix $\mathbf{G}$.
Since $\mathbf{u}$ enters additively, $\mathbf{G}$ is obtained by closing the linear model of Sec.~\ref{sec:platform} with the feedback controller.
The closed-loop model is discretized at the sampling time of the learner, and $\mathbf{G}$ is the lower block-triangular Toeplitz matrix of the impulse-response coefficients $\mathbf{C}\mathbf{A}^{k}\mathbf{B}$, $k = 0, \dots, N-1$, of the resulting discrete-time model $(\mathbf{A}, \mathbf{B}, \mathbf{C})$.
$\mathbf{G}$ is computed once and is not updated during learning.

\subsubsection{Update}
With $\mathbf{S}_t = \mathbf{G} \mathbf{J}_t$, the parameters are updated as
\begin{align}
    \boldsymbol{\Lambda}_t &= \mathbf{S}_t^\top \mathbf{Q} \mathbf{S}_t + \alpha\, \mathbf{J}_t^\top \mathbf{J}_t + \epsilon\, \mathbf{I}, \label{eq:lambda}\\
    \boldsymbol{\omega}_{t+1} &= \boldsymbol{\omega}_t - \eta\, \Big(\frac{1}{H} \sum_{j=t-H+1}^{t} \boldsymbol{\Lambda}_j\Big)^{-1} \mathbf{S}_t^\top \mathbf{Q}\, \mathbf{e}_t, \label{eq:update}
\end{align}
with step size $\eta$.
Since $\mathbf{J}_t \Delta\boldsymbol{\omega}$ approximates the change of the feedforward wrench, the term weighted by $\alpha$ penalizes large changes of $\mathbf{U}_t$ between iterations, and $\epsilon$ adds Levenberg--Marquardt damping, which keeps the matrix invertible.
This corresponds to Algorithm~2 of~\cite{ma2026stochastic}, except that the curvature matrix is averaged over the last $H$ iterations instead of all past iterations.
Since $\mathbf{J}_t$ changes with $\boldsymbol{\omega}_t$, curvature information from early iterations becomes outdated, and the window discards it while still damping successive steps.
The curvature matrix has as many rows and columns as the network has parameters, so the memory required to compute the update grows with the square of the number of parameters.
This limits the network's size, which may become restrictive in more complex tasks.

\subsubsection{Training and evaluation trajectories}
Training setpoints are generated randomly per axis as sequences of quintic transitions of random duration to uniformly sampled targets, within bounds on orientation, position and speed that define the distribution $\mathcal{D}$.
At regular intervals, the system tracks a fixed evaluation trajectory without updating the parameters.
It consists of sinusoids whose phase follows a quintic time scaling, so that it starts and ends at rest.
Its positions, angles and speeds stay within the bounds of the training trajectories.
Feedback-only performance is obtained by tracking the same trajectory with $\mathbf{u} = 0$.
If training is interrupted, for example by a communication problem with the electrical drivers, training resumes from the parameters with the lowest evaluation loss.
To reach higher speeds on the levitator, the training speed bounds and the evaluation speed are increased in stages after convergence.
Each stage starts from the previous parameters.

\subsection{Ball Balancing}
\label{sec:method:ball}

To test H3, the controller trained for tip pose tracking is cascaded with a higher-level feedback controller that balances a ball on the plate at the tip of the continuum robot.
This ball-balancing controller is a discrete-time linear-quadratic regulator based on the unstable linearized dynamics of a solid ball rolling on a tilted plate, $\ddot{x}_\mathrm{b} = \tfrac{5}{7} g\,\theta$ and $\ddot{y}_\mathrm{b} = -\tfrac{5}{7} g\,\phi$.
It computes the current tilt setpoints from the ball position measured by the motion capture system.
Since the policy~\eqref{eq:policy} takes a window of setpoints that includes $h_r$ future inputs, these setpoints are predicted by simulating the closed-loop ball model forward.
The plate position setpoint follows the predicted ball position, and an additional feedforward torque compensates the weight of the ball about the tip.
The policy parameters are not updated during balancing.
They were trained without the ball, so both the setpoints and the dynamics differ from those seen during training.
\section{Results}
\label{sec:results}

\begin{figure}[t]
  \centering
  \includegraphics[width=\columnwidth]{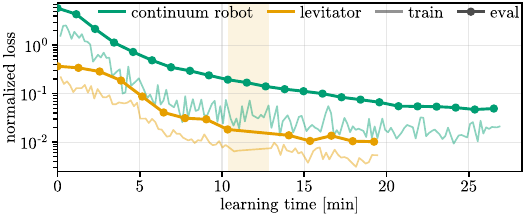}
  \vspace{-9mm}
  \caption{Training and evaluation loss~\eqref{eq:loss} over learning time in both settings, normalized by the number of samples per trajectory. Since $\mathbf{Q}$ differs between the settings, their losses cannot be compared. Training on the levitator was interrupted for \SI{152}{s} by a communication problem with the electrical drivers (shaded), during which no parameter changes were retained.}
  \label{fig:loss}
  \vspace{-3mm}
\end{figure}

\begin{figure}[t]
  \centering
  \includegraphics[width=\columnwidth]{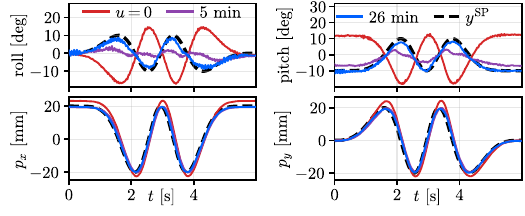}
  \vspace{-9mm}
  \caption{Continuum robot: tracking of the evaluation trajectory without learning (red), after \SI{5}{\minute} of learning (purple) and after convergence (blue), with the setpoint $\mathbf{y}^{\mathrm{SP}}$ shown dashed. The high-frequency oscillation of the angles is likely caused by the limited actuation bandwidth of the electrical drivers.}
  \label{fig:cath_tracking}
  \vspace{-5mm}
\end{figure}

\begin{figure*}[t]
  \centering
  \includegraphics[width=\textwidth]{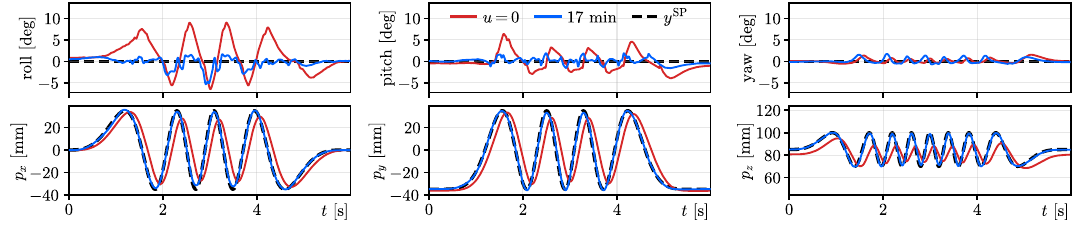}
  \vspace{-8.5mm}
  \caption{Levitator: tracking of the evaluation trajectory without learning (red) and after convergence (blue), with the setpoint $\mathbf{y}^{\mathrm{SP}}$ shown dashed. The learned feedforward wrench reduces the RMS position error from 20.7 to \SI{1.7}{mm}. Yaw is not part of the task and is shown for completeness.}
  \label{fig:lev_tracking}
  \vspace{2mm}
  \includegraphics[width=\textwidth]{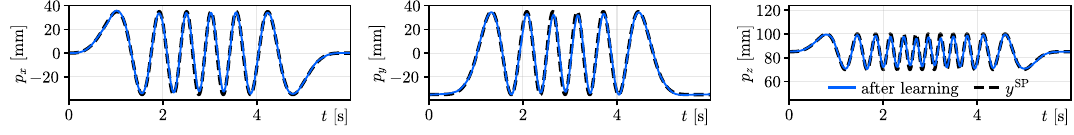}
  \vspace{-8.5mm}
  \caption{Levitator: position tracking of the evaluation trajectory after speed increases. The levitator reaches \SI{50}{cm/s} with an RMS position error of \SI{2.6}{mm}.}
  \label{fig:lev_fast}
  \vspace{-6mm}
\end{figure*}

\subsection{Learning on Random Trajectories}
\label{sec:results:random}
At each iteration, the controller tracks a reference trajectory randomly sampled from $\mathcal{D}$.
The tracking loss on that trajectory provides a stochastic estimate of the current controller's expected loss under $\mathcal{D}$, the objective defined in Sec.~\ref{sec:method:learning}.
In both settings, training and evaluation loss followed the same downward trend (Fig.~\ref{fig:loss}).
The evaluation trajectory was held fixed and supplied no gradient updates.
Its declining loss therefore shows that compensation learned from randomly sampled trajectories also improved tracking on a separate reference.
This transfer, together with the lower tracking errors observed relative to feedback control alone (Secs.~\ref{sec:results:robot} and~\ref{sec:results:levitator}), supports H2, which predicts that the learned compensation generalizes to unseen trajectories from $\mathcal{D}$.
The evaluation loss reached a plateau after approximately \SI{20}{\minute} of active training on the continuum robot and \SI{15}{\minute} on the levitator.

\subsection{Magnetic Continuum Robot}
\label{sec:results:robot}
The evaluation trajectory of the continuum robot moves the tip twice around a circle of \SI{2}{cm} radius within \SI{6}{s}, at a peak tip speed of about \SI{8}{cm/s}, with the tip tilted \SI{10}{\degree} towards the center, at the boundary of the training range (Fig.~\ref{fig:cath_tracking}).
With feedback control alone, roll and pitch move opposite to their setpoints because of the coupling between translation and rotation of the tip, while the position overshoots the circle.
After \SI{5}{\minute} of learning, roll and pitch no longer move opposite to their setpoints, and with further learning their amplitude approaches that of the setpoints.
After learning, the position follows the circle closely, and roll and pitch track their setpoints in phase, with peaks within \SI{2}{\degree} of the setpoint peaks.
The RMS position error decreases from 4.5 to \SI{1.2}{mm}.
The remaining offset in orientation likely reflects a physical limitation of the robot: its fixed length and stiffness restrict which combinations of tip position and orientation are feasible, and a \SI{2}{cm} displacement combined with a \SI{10}{\degree} inward tilt may lie outside this range.
In contrast, the RMS position error over the final 10 training trajectories is only \SI{0.82}{mm}.

With the ball-balancing controller (Sec.~\ref{sec:method:ball}), the continuum robot kept the ball on its tip until the run was stopped manually after \SI{2}{\minute}.
The ball did not come fully to rest.
Without the learned feedforward wrench, the ball fell off immediately.
Since the learned parameters were trained without the ball and remain fixed, this supports H3.

\subsection{Magnetic Levitator}
\label{sec:results:levitator}

The evaluation trajectory of the levitator consists of four revolutions of a horizontal circle of \SI{35}{mm} radius within \SI{6}{s}, with a superimposed vertical oscillation of \SI{15}{mm} amplitude at twice the frequency, reaching peak speeds above \SI{35}{cm/s} (Fig.~\ref{fig:lev_tracking}).
Without learning, the levitator lags behind the setpoint, and its height deviates by up to \SI{20}{mm} from the setpoint.
After learning, the position closely follows the setpoint, and the RMS of the Euclidean position error decreases from 20.7 to \SI{1.7}{mm}.
The orientation still oscillates, but the peak roll and pitch errors decrease from \SI{9.0}{\degree} and \SI{6.4}{\degree} to \SI{5.3}{\degree} and \SI{1.9}{\degree}, respectively.
Since the orientation was not excited during training, exciting it explicitly could improve its tracking.

The training speed bounds and the evaluation speed were then increased in two stages, by factors of $5/4$ and $6/5$, so that each stage adds one revolution to the evaluation trajectory.
With feedback control alone, the levitator could not follow this trajectory and went unstable.
After learning at this speed, it reaches \SI{50}{cm/s} on the \SI{35}{mm} circle, although it tracks less accurately than at the lower speed, with an RMS position error of \SI{2.6}{mm} (Fig.~\ref{fig:lev_fast}).
\section{Discussion}
\label{sec:discussion}
In this work, we demonstrate stochastic online learning of a feedforward correction signal for remote magnetic control on a continuum robot and a magnetic levitator. We train a neural network from scratch on the hardware to predict the wrench from the reference trajectory and add it to the output of a stabilizing feedback controller. After each iteration, a linear model of the closed loop provides an approximate gradient for updating the network from the measured tracking error. On unseen trajectories, the tracking loss levels off after about \SI{20}{\minute} on the continuum robot and \SI{15}{\minute} on the levitator. Compared with feedback control alone, the learned wrench enables simultaneous tip position and orientation tracking on the continuum robot and reduces the levitator's RMS position error by more than an order of magnitude, supporting H2. With staged speed increases during training, the levitator reaches \SI{50}{cm/s}, a speed at which feedback control alone fails. On the continuum robot, the learned wrench also enables ball balancing with a higher-level controller for two minutes without retraining, supporting H3. The approach requires only a linear dynamical model, which can be as simple as a double integrator closed with the feedback controller, as on the levitator.

Testing H1 requires a comparison with a model-free baseline. We plan to train proximal policy optimization (PPO)~\cite{schulman2017ppo} online on the same hardware, using the same trajectory distribution, policy inputs and outputs, and a reward function based on the same tracking objective, without pre-training. We will compare the number of samples required to reach the tracking loss at which the proposed method plateaus, the loss after a fixed sample budget, and the training-loss fluctuations.

We plan to assess the consistency of tracking performance and convergence time across independent training runs. During ball balancing, the system currently exhibits oscillations. Training the feedforward model on faster reference trajectories may reduce these oscillations by improving tracking of the rapid corrective motions commanded by the ball-balancing controller.

\section*{Acknowledgement}
The authors would like to thank the Max Planck ETH Center for Learning Systems, the Swiss National Science Foundation, and the German Research Foundation for the financial support. Additionally, the authors utilized ChatGPT and Claude for sentence restructuring
to improve the readability of the manuscript. 

\bibliographystyle{plainnat}
\bibliography{references}
\end{document}